\documentclass{article}

\usepackage{microtype}
\usepackage{graphicx}
\usepackage{subcaption}
\usepackage{booktabs}
\usepackage{hyperref}

\makeatletter\@namedef{ver@algorithmic.sty}{2009/08/24}\makeatother
\PassOptionsToPackage{sort&compress}{natbib}

\usepackage[preprint]{icml2026}
\hypersetup{pdfsubject={}}
\usepackage{amssymb}
\usepackage{xspace}
\usepackage{etoolbox}
\usepackage[utf8]{inputenc}
\usepackage[T1]{fontenc}
\usepackage{float}
\usepackage{capt-of}
\usepackage{multirow}
\usepackage{amsfonts}
\usepackage{amsmath,amsthm}
\newtheorem{theorem}{Theorem}
\newtheorem{lemma}{Lemma}
\newtheorem{proposition}{Proposition}
\newtheorem{corollary}{Corollary}
\usepackage{nicefrac}
\usepackage{algorithm}
\usepackage{algpseudocode}
\algrenewcommand{\algorithmiccomment}[1]{\hfill\textcolor{blue!70!black}{$\triangleright$ #1}}
\newcommand{\Step}[1]{\Statex\vspace{2pt}\textcolor{green!45!black}{\textbf{#1}}}

\algrenewcommand\algorithmicrequire{\textbf{Input:}}
\algrenewcommand\algorithmicensure{\textbf{Output:}}

\newcommand{\resultheading}[1]{%
  \multicolumn{1}{c}{\bfseries\begin{tabular}[c]{@{}c@{}}#1\end{tabular}}}

\makeatletter
\newcommand{\standardfootnotesize}{\@setfontsize\footnotesize\@viiipt{9.5}}
\makeatother
\AtBeginEnvironment{table}{\let\footnotesize\standardfootnotesize}
\AtBeginEnvironment{table*}{\let\footnotesize\standardfootnotesize}
\AtBeginEnvironment{algorithm}{\let\footnotesize\standardfootnotesize}
\AtBeginEnvironment{algorithm*}{\let\footnotesize\standardfootnotesize}

\setcitestyle{numbers,square,citesep={,}}

\newcounter{pagebeforesuppl}
\newcommand{\maketitlesupplementary}{%
  \setcounter{page}{\value{pagebeforesuppl}}%
  \newpage
  \twocolumn[
    \centering
    \Large
    \textbf{Appendices}\\
    \vspace{1.0em}
  ]%
}

\icmltitlerunning{Honey, I Shrunk the Video Model: Ultra-Low-Memory Perception with Tapped Feature Delays}

\begin{document}

\twocolumn[
  \icmltitle{Honey, I Shrunk the Video Model: Ultra-Low-Memory Perception with\\ Tapped Feature Delays}

  \icmlsetsymbol{intern}{\dag}
  \begin{icmlauthorlist}
    \icmlauthor{Vignesh Sundaresha}{intern,UIUC}
    \icmlauthor{Kevin Chan}{Google}
    \icmlauthor{Achin Kulshrestha}{Google}
    \icmlauthor{Lav R. Varshney}{Stony Brook University}
  \end{icmlauthorlist}

  \icmlaffiliation{UIUC}{University of Illinois Urbana-Champaign, Urbana, USA}
  \icmlaffiliation{Google}{Google LLC, Mountain View, USA}
  \icmlaffiliation{Stony Brook University}{Stony Brook University, Stony Brook, USA}

  \icmlcorrespondingauthor{Vignesh Sundaresha}{vs49@illinois.edu}

  \vskip 0.3in

  {\centering
     \includegraphics[width=\linewidth]{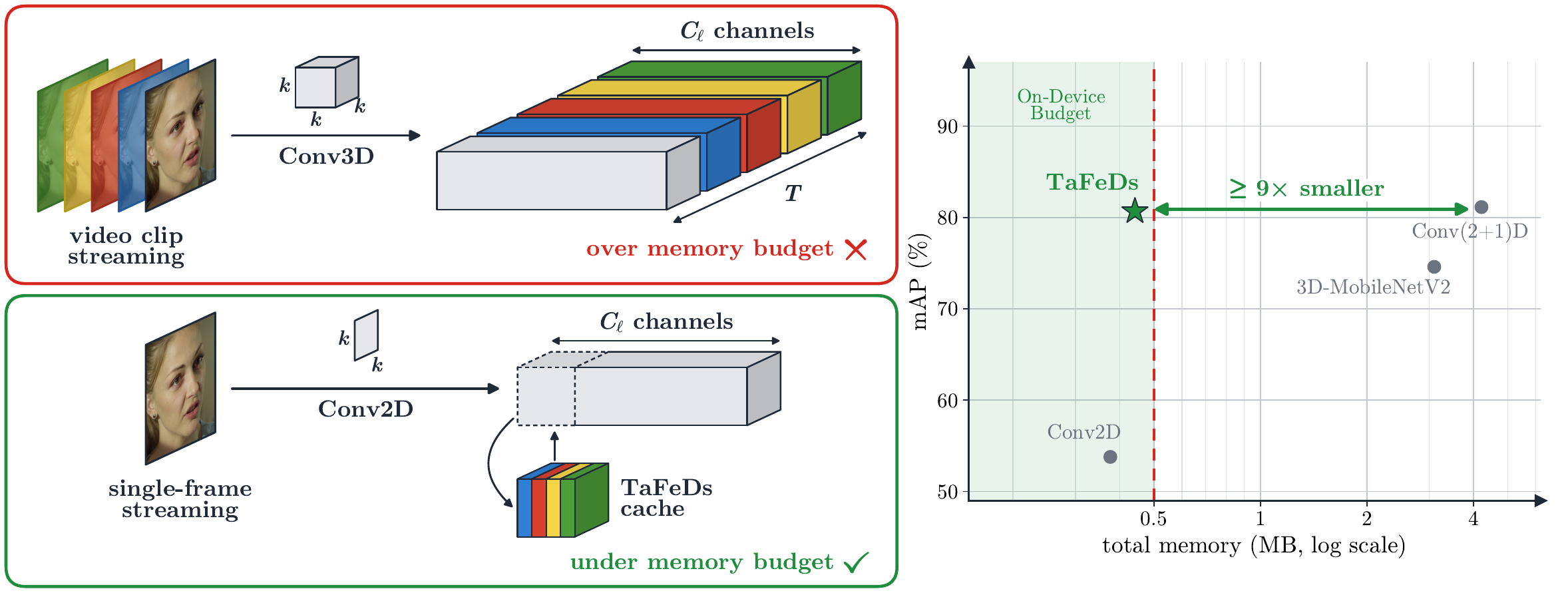}\par
     \captionof{figure}{\textbf{TaFeDs achieves 3D-CNN performance within 2D-CNN memory footprints.} \textbf{Left:} Standard 3D convolutions process multi-frame clips, resulting in massive activation memory that violates edge constraints. In contrast, TaFeDs processes single frames through a 2D backbone but maintains a highly compressed, layer-wise temporal cache to aggregate historical context. \textbf{Right:} On AVA~\cite{gu2018ava}, TaFeDs achieves state-of-the-art causal performance under the strict 0.5MB micro-controller budget (dotted line), matching the accuracy of the heavy Conv(2+1)D model with a ${\ge}9\times$ reduction in active memory.}\label{fig:hero}\par
  }
  \vskip 0.2in
]

\printAffiliationsAndNotice{\textsuperscript{\dag}Work done in part during internship at Google. }

\captionsetup[table]{position=below}
\begin{abstract}
    Embedded vision systems such as AI glasses and micro-robotics require continuous multi-frame video understanding for robust state estimation and decision making. However, deploying temporal vision models on these devices is bottlenecked by extreme memory, power, and latency constraints. To address the strict memory envelopes (< 0.5MB) of such processing units, we introduce \textbf{Ta}pped \textbf{Fe}ature \textbf{D}elay\textbf{s} (TaFeDs), a novel architecture that enables single-frame input streaming models to integrate temporal context without the prohibitive activation memory overhead of standard 3D convolutions. Further, we formulate a theoretically-principled cache allocation algorithm (CAA) that distributes temporal lags and channel capacities across the TaFeDs cache under a fixed byte budget. We also provide an interpretability analysis demonstrating that the cache selectively retains task-critical spatial semantics. Operating under identical memory and compute constraints, TaFeDs outperforms our primary efficiency baseline, the Temporal Shift Module (TSM), by a median of 8.6 points across all benchmarks, while achieving the same performance as the heavier temporal convolutional modules with $9\times$ less memory.
\end{abstract}

\section{Introduction}
\label{sec:intro}
The increasing computational capability of edge microcontrollers has driven a paradigm shift toward on-device AI, prioritizing low latency and data privacy. While devices like smartphones benefit from relatively large resource pools, next-generation wearables, such as AI glasses, operate under stringent microcontroller constraints. These systems typically possess memory, compute, and power budgets two to three orders of magnitude smaller than mobile phones~\cite{lin2020mcunet}, severely hindering the deployment of robust video perception models. Similar constraints govern centimeter-scale microrobots~\cite{hu2020coping, hu2018colias}, which must perceive motion from a live camera stream using only an onboard microcontroller.

Continuous visual perception in real-world environments fundamentally requires integrating temporal context across streaming video frames.
However, the aforementioned hardware constraints force current on-device systems to rely heavily on single-frame processing. Buffering multiple frames and their high-dimensional activations quickly exceeds typical on-chip storage budgets, which are capped at approximately $0.5$MB~\cite{lin2020mcunet, banbury2021micronets, lin2021mcunetv2}. The smallest model in existing literature that does a relevant video task is LR-ASD~\cite{liao2025lr}, which performs active-speaker detection. It has $0.84$M weight parameters, but needs $4.7$MB of active memory for activations to do temporal video processing, which is $10\times$ more than what we can afford on existing microcontrollers~\cite{lin2020mcunet, banbury2021micronets, lin2021mcunetv2}.

The main objective of our work is to design vision models that can analyze multiple frames of temporal context while fitting within extreme memory constraints ($<0.5$MB). Existing temporal architectures are ill-suited for this ultra-low memory regime. Vision transformers entail prohibitive computational overhead, and their global temporal attention mechanisms scale poorly with memory. 3D convolution~\cite{tran2015learning} and a cheaper version of it used by LR-ASD~\cite{liao2025lr} ((2+1)D convolution~\cite{tran2018closer}) demand unsustainable activation memory. While the Temporal Shift Module (TSM)~\cite{lin2019tsm} offers a memory-efficient alternative by caching a fraction of features from the immediate previous frame, its temporal receptive field is restricted to a single-step lookback. To overcome this, we propose Tapped Feature Delays (TaFeDs), a causal video architecture that maintains a curated cache of features from multiple past timeframes, drastically expanding the temporal horizon with minimal memory overhead. Our main contributions are as follows.
\begin{itemize}
    \item Tapped Feature Delays (TaFeDs): We propose a novel causal video architecture optimized for extreme memory constraints that caches curated features from multiple past frames to extend the temporal receptive field.
    \item Cache allocation algorithm (CAA): We identify the allocation problem to be a submodular knapsack problem and design a theoretically-principled algorithm that optimizes the assignment of temporal lags and channel capacities across network layers given a strict byte budget.
    \item Interpretability analysis: We describe the semantic properties of the TaFeDs cache, demonstrating how spatial focus dictates temporal performance.
    \item Generalization across tasks: We show empirical evaluations across diverse tasks (active speaker detection---AVA/Ego4D, hand gesture recognition---IPN/Jester, keystep recognition---EgoExo4D/MERL, and obstacle prediction---Thymio) and demonstrate a median improvement of 8.6 points over TSM under identical constraints.
\end{itemize}

\section{Related Work}
\label{sec:related}

\subsection{Efficient Video Models}
\label{sec:related-video}
3D convolutions and their factorized (2+1)D variants~\cite{tran2015learning,tran2018closer,feichtenhofer2020x3d,kopuklu2019resource} process multiple frames as input, so their activation memory grows with the number of frames and stays large even at sub-million parameters~\cite{kopuklu2019resource}. Streaming versions~\cite{kondratyuk2021movinets,hedegaard2022continual} process one frame at a time but keep $k_T{-}1$ past feature maps with all their channels before every temporal kernel, which still exceeds on-chip memory budgets. We use the (2+1)D trunk of LR-ASD~\cite{liao2025lr} as our baseline from this family.

TSM~\cite{lin2019tsm} requires significantly less activation memory. It replaces a fixed fraction of the channels in each layer of a 2D network with the corresponding channels of an adjacent frame. The online version~\cite{lin2022tsmedge} uses only the previous frame, so each layer caches only a fraction of its last output. Later work selects which channels are shifted~\cite{sudhakaran2020gate,meng2021adafuse}, by how much~\cite{wu2021multiscale}, reweights frames~\cite{liu2021tam,li2020tea}, or learns the shift offsets~\cite{shao2020temporal,fan2020rubiksnet}. These methods work on a clip that is already in memory, where a longer shift is free. AdaFuse~\cite{meng2021adafuse} reuses only the previous frame, the case online TSM already covers.

In the causal setting, every cached frame consumes memory, and existing works which use single-frame streaming models have only considered a single lag. We question this choice. For the same number of bytes, a layer can keep a narrow slice of several past frames instead of a wide slice of one, such that the next convolution sees motion over several time scales. 
Reading several delayed copies of a signal is an established idea~\cite{waibel1989phoneme,oord2016wavenet,zhang2015fsmn,rybakov2020streaming}, but in those models the stored state is unconstrained and is not traded against anything. To our knowledge, exchanging channels for lags at a fixed cache size has not been studied for causal video models and our work is the first to propose the use of multiple lags under a fixed memory budget. It also raises a new question, namely how many past frames each layer should keep under a shared budget, which Section~\ref{sec:caa} treats as an allocation problem.

There exist active speaker detectors~\cite{liao2023light,liao2025lr,kundu2024streaming} and online action detection~\cite{xu2021lstr,an2023miniroad} which are tiny and provide good performance. We compare against works like LR-ASD~\cite{liao2025lr} and SPELL~\cite{min2022intel} on our tasks. Video transformers~\cite{bertasius2021timesformer,tong2022videomae,wu2022memvit} start at about 22\,M parameters and are outside our regime.
\subsection{Vision Models for Microcontrollers}
\label{sec:related-device}
On a microcontroller the limiting factor is usually the peak activation memory (PAM), i.e., the largest sum of the input and output of any layer, rather than the number of parameters~\cite{lin2020mcunet,lin2021mcunetv2,lin2024tinyml}. Many methods reduce the footprint of a single forward pass, including quantization and pruning~\cite{han2016deep,jacob2018quantization,he2018amc}, low rank factorization~\cite{jaderberg2014speeding}, distillation~\cite{hinton2015distilling}, architecture search~\cite{cai2019proxylessnas,lin2020mcunet,banbury2021micronets}, inference on image patches~\cite{lin2021mcunetv2}, universal lossless compression~\cite{basu2023universal}, and operator scheduling~\cite{ahn2020ordering}. They can be combined with ours, since we target the state kept from one frame to the next.

Very little TinyML work handles more than one frame. The only example we know of is StreamTinyNet~\cite{shalby2024streamtinynet}, which keeps the full feature maps of the last ten frames and is evaluated on three Jester classes. We are not aware of any causal temporal model that fits weights, activations, and state in 1\,MB on several standard video benchmarks.

\subsection{Budgeted Allocation}
\label{sec:related-alloc}
Deciding which caches to keep under a byte limit means maximizing a set function under a knapsack constraint. For submodular functions, greedy selection by gain per unit cost can be arbitrarily bad on its own, but it is within $1 - 1/e$ of the optimum when compared with the best single item or started from a few items of high value~\cite{khuller1999budgeted,sviridenko2004note,nemhauser1978analysis}. Das and Kempe~\cite{das2011submodular} extend such guarantees to approximately submodular objectives through a submodularity ratio. Caching several lags leads to a problem of this form, with the cache of the first layer as the single large item, and Theorem~\ref{thm:caa} carries the seeded greedy argument over to it.

Allocating a resource layer by layer is also familiar from mixed precision quantization~\cite{wang2019haq,dong2019hawq}. We allocate temporal state instead of bits and estimate what each layer gains with a linear probe on frozen features~\cite{alain2016understanding,evci2022head2toe}.
\section{Approach}
\subsection{Tapped Feature Delays Architecture}
\label{sec:tafeds}
\begin{figure}[t]
\centering
\includegraphics[width=\linewidth]{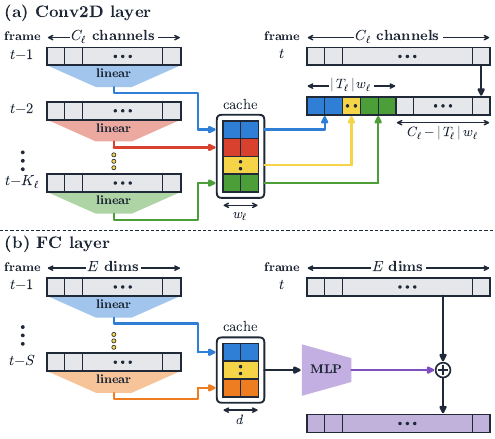}
\caption{TaFeDs architecture. \textbf{Top}: Output features of the $\ell$-th layer for each timeframe are passed through linear weights to compress the necessary information from that frame into $w_\ell$ channels. This is done for each of the $K_\ell$ frames and among these, only $|T_{\ell}|$ taps (red skipped) are passed to the next layer's input. \textbf{Bottom}: While storing into the cache part follows the same path as a conv layer, the FC cache adds an MLP with a skip connection before sending the input to the FC layer.}

\label{fig:tafeds}
\end{figure}

TaFeDs grants temporal context to a 2D convolutional network by inserting lightweight feature caches between its layers (Figure~\ref{fig:tafeds}). At each cached convolutional layer $\ell$, a rolling feature cache holds compressed $w_{\ell}$-channel features from $K_\ell$ previous frames ($t{-}1, \dots, t{-}K_\ell$) at spatial resolution $H_\ell \times W_\ell$. When a new frame arrives at time~$t$ and layer~$\ell$ computes its $C_\ell$-channel output features, TaFeDs performs a three-step process: \emph{write}, \emph{read}, and \emph{roll}.

First, at each cached convolutional layer $\ell$, a learned \emph{write} head uses a $1{\times}1$ convolution to compress all $C_{\ell}$ channels of the layer's features into $w_{\ell}$ channels. This compressed feature map is held aside until the \emph{roll} step, when it will be placed in the layer's feature cache. When training, this $1{\times}1$ convolution is initialized to the identity on the first $w_\ell$ channels (and zero elsewhere), so that training starts from a direct channel slice and adapts only where performance benefits.

Second, the layer \emph{reads} a chosen set of lag indices $T_\ell \subseteq \{1, \dots, K_\ell\}$ from the $K_\ell$ cached features to form a set of $|T_\ell|$ feature taps. These feature taps are then used to overwrite the first $|T_\ell| w_\ell$ channels of the current output, providing $|T_\ell| w_\ell$ channels of past temporal context, and leaving $C_\ell - |T_\ell| w_\ell$ channels of information from the current frame. The resulting output is given as input to layer $\ell{+}1$, allowing its spatial convolution to see past and present features side-by-side at aligned spatial cells.

Finally, the cache \emph{rolls}. The $K_\ell$ stored features shift by one step in a first-in, first-out manner. The stored feature at $t{-}K_\ell$ is dropped and the feature for the current frame at time~$t$ (calculated during the \emph{write} step) is inserted into the cache for future frames to use. 

Before the final fully connected (FC) classifier, a similar rolling slot cache holds compressed $d$-length embeddings from $S$ previous frames. However, unlike with convolutional layers, the FC \emph{read} step aggregates the $S$ slots with a learned weighted sum followed by a ReLU, projects it back to the original embedding size, and adds it to the current embedding before the classifier. The convolutional caches capture short-range spatial motion at each layer's resolution, while the FC cache accumulates longer-term evidence across the last $S$ frames. At 8-bit precision, they require $K w_\ell H_\ell W_\ell$ bytes per cached convolutional layer plus $S d$ bytes at the embedding. This combined cache must fit within our memory budget.

\subsection{Cache Allocation Algorithm}
\label{sec:caa}

\begin{figure*}[t]
    \centering
    \includegraphics[width=\linewidth]{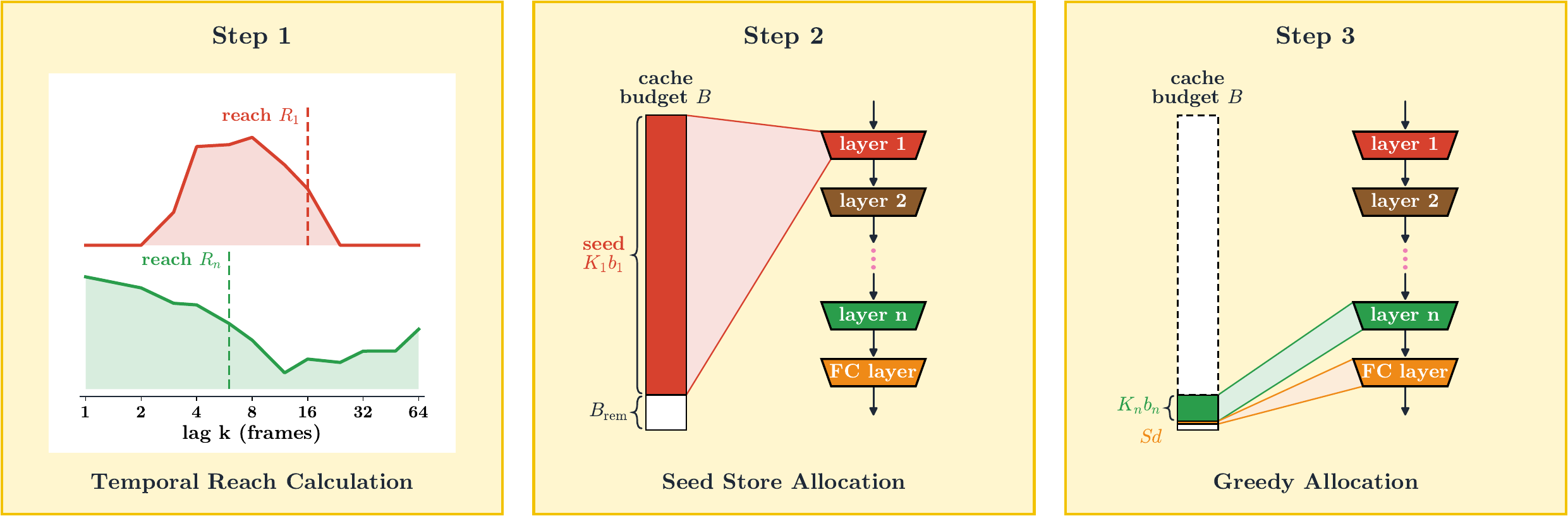}
    \caption{\textbf{Overview of the cache allocation algorithm (CAA).} \textbf{Step 1} measures the temporal reach $R_\ell$, identifying the maximum historical context that influences the current frame. \textbf{Step 2} allocates a foundational seed cache to the earliest high-resolution layer. \textbf{Step 3} distributes the remaining memory budget across non-seed layers using a greedy strategy to maximize the gain per byte.}
    \label{fig:caa}
\end{figure*}

\textbf{Problem setup.}
Given a trained single-frame convolutional network, its training data, and a cache budget $B$, we must decide which layers should cache past features, how many past frames' features each cache should keep, and at which lags to read the $|T_\ell|$ taps from the cache when replacing channels (Algorithm~\ref{alg:caa}, Figure~\ref{fig:caa}). Because TaFeDs's $1{\times}1$ write head already learns the best linear projection from $C_{\ell}$ to $w_{\ell}$ channels, we do not need to choose which individual channels to store in the cache. We only need to specify the width $w_\ell$, which we fix to $w_\ell = \max(1, \lfloor C_\ell / 16 \rfloor)$ (keeping at least one channel when $C_\ell < 16$). Using a narrow $1/16$ slice keeps the per-frame byte cost $b_\ell = w_\ell H_\ell W_\ell$ (at 8-bit precision) small to afford longer frame histories, allowing us to read up to $|T_\ell| = 8$ taps before reaching our half-channel cap ($|T_\ell| w_\ell \le C_\ell / 2$), which preserves at least half of each layer's channels for the present frame.

Buffering $K_\ell$ consecutive frames at layer~$\ell$ costs $K_\ell b_\ell$ bytes regardless of how many taps $|T_\ell|$ are read, and a cache allocation $X$ (including the fixed FC cache) must stay within the total budget $B$. However, there are exponentially many valid choices of $(K_\ell, T_\ell)$ across layers, and measuring the accuracy $f(X)$ of even one candidate requires training the network from scratch. Instead of searching over candidate allocations, we estimate an approximate allocation of $X^\star$ directly from the trained Conv2D network without any additional training.

\textbf{Seeded greedy allocation.}
Let $\Delta(i \mid X) = f(X \cup \{i\}) - f(X)$ denote the accuracy gain of adding a candidate layer cache $i$ (of cost $c_i$ bytes) to an existing cache allocation $X$, and let $X^\star$ be an optimal cache allocation within budget $B$.
Two properties of $f$ govern this cache allocation problem. First, under our half-channel cap, adding a cache does not reduce accuracy, since the network can learn to ignore uninformative taps. Second, when caches at different layers capture overlapping motion cues, their combined gain is smaller than the sum of their individual gains. We quantify this relationship by the submodularity ratio~\cite{das2011submodular} over valid sets $A$ with joint gain $\Delta(A \mid X) = f(X \cup A) - f(X) > 0$:
\[
  \gamma \;=\; \min_{X, A} \frac{\sum_{i \in A} \Delta(i \mid X)}{\Delta(A \mid X)},
\]
where $\gamma \geq 1$ indicates overlapping or independent (submodular) gains and $\gamma < 1$ indicates synergistic gains.

A natural strategy is using a greedy allocation: iteratively add the candidate cache with the highest gain per byte, $\Delta(i \mid X)/c_i$, that still fits in the remaining budget. However, this suffers from a classic knapsack trap. Deeper layers have low spatial resolution, so their caches cost very few bytes. This gives them a high gain-per-byte ratio even when their total accuracy gain is modest. Early high-resolution layers deliver a much larger total accuracy gain, but their large spatial size makes them expensive in bytes, lowering their gain-per-byte ratio. Plain greedy allocation therefore picks the small deep-layer caches first, consuming enough of the budget that the large early-layer cache no longer fits and leaving the model with only coarse, overlapping features. Conversely, allocating only that single early-layer cache leaves any remaining budget unused. Seeded greedy allocation, denoted $\mathrm{SG}(s)$, resolves both issues by committing first to one high-value seed cache $s$, and then spending the remaining budget greedily by gain per byte.

\noindent\fbox{\parbox{\dimexpr\linewidth-2\fboxsep-2\fboxrule}{%
\begin{theorem}[Seeded greedy allocation guarantee]\label{thm:caa}
Let the seed $s$ belong to an optimal allocation $X^\star$, and let $\delta$ be the marginal gain of the first candidate cache that the greedy phase skips because it exceeds the remaining budget. Then
\[
f(\mathrm{SG}(s)) \;\ge\; (1 - e^{-\gamma})\, f(X^\star) \;+\; e^{-\gamma} f(\{s\}) \;-\; \delta .
\]
In particular, $\mathrm{SG}(s)$ achieves at least $(1 - e^{-\gamma})\,f(X^\star)$ ($63\%$ when $\gamma = 1$) whenever $f(\{s\}) \ge e^{\gamma}\delta$. Neither unseeded greedy allocation nor a single cache alone has any constant-factor guarantee, as either can recover an arbitrarily small fraction of $f(X^\star)$ regardless of budget.
\end{theorem}
}}

The proof follows from the budgeted greedy argument of~\cite{khuller1999budgeted}, with the submodularity ratio of~\cite{das2011submodular}, applied to the budget that remains after the seed is chosen. When caches overlap ($\gamma \ge 1$), Theorem~\ref{thm:caa} guarantees that $\mathrm{SG}(s)$ recovers a convex combination of $f(X^\star)$ and $f(\{s\})$, minus at most the single skipped cache $\delta$ (full proofs in Appendix~\ref{app: full proof}). Note that Theorem~\ref{thm:caa} assumes idealized conditions (one candidate cache per layer, the seed $s$ being in $X^\star$, and knowing each candidate's exact accuracy gains). Rather than guaranteeing global optimality over every possible $(K_\ell, T_\ell)$ or providing direct bounds on the algorithm, it motivates the CAA's two-stage design: committing first to a seed cache, and then ranking the remaining layers using a proxy for gain per byte.

\textbf{Step 1: Measuring each layer's temporal reach.}
Adjacent video frames are often nearly identical, so caching only the immediately preceding frame provides limited temporal context, while frames too far in the past become unrelated to the current frame's prediction. To measure how far back a cache at layer~$\ell$ should look (its temporal \emph{reach} $R_\ell$) without exhaustively training new models, we run a frozen Conv2D network frame-by-frame on held-out training videos and evaluate candidate lags using a closed-form ridge regression \emph{linear probe} at each layer. Given a chosen set of lags, the linear probe predicts the label at frame~$t$ from $F_\ell(t)$ together with pooled motion differences $|F_\ell(t) - F_\ell(t-k)|$ and measures the held-out mAP gain over fitting on $F_\ell(t)$ alone.

\begin{figure}[t]
\centering
\includegraphics[width=\linewidth]{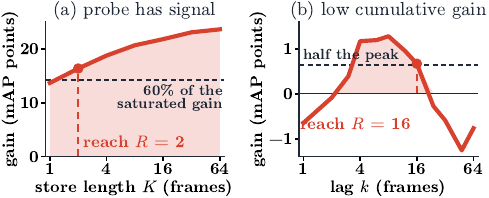}
\caption{\textbf{Left}: MERL Shopping example ($> 5$ mAP gain) where reach $R_\ell$ is the smallest lag reaching $60\%$ of the saturated gain.  \textbf{Right}: IPN Hand Example ($< 5$ mAP gain) where the reach $R_\ell$ is the last lag before the gain drops below half of its peak.
}
\label{fig:reach}
\end{figure}

We first test cumulative lag sets, stacking lags up to $K_\ell$ for increasing $K_\ell \le 64$. Because earlier lags remain included as $K_\ell$ grows, this cumulative gain rises and plateaus. When the curve rises at least $5$ mAP points (plateau reflects real signal rather than noise), we set $R_\ell$ to the smallest $K_\ell \ge 2$ reaching $60\%$ of the saturated gain (Figure~\ref{fig:reach}a).

Otherwise, when the cumulative curve stays nearly flat ($< 5$ mAP gain), we instead test each lag $k$ individually. This single-lag gain rises over the duration of a motion and decreases once frame $t{-}k$ is too old. In this case, we set $R_\ell \ge 2$ to the last lag before the curve drops below half of its peak (Figure~\ref{fig:reach}b). Algorithm~\ref{alg:caa} functions are described in Appendix~\ref{app:caa}.

\textbf{Step 2: Allocating the seed cache.}
Theorem~\ref{thm:caa} requires committing first to the single large, high-value cache belonging to $X^\star$. Because spatial resolution $H_\ell W_\ell$ shrinks faster with depth than channel count $C_\ell$ grows (typically $4{\times}$ fewer pixels vs.\ $2{\times}$ more channels per downsample), the highest-resolution layers have the largest per-frame byte cost $b_\ell$---making them the expensive caches that plain greedy allocation misses.
Among the highest-resolution layers that can fit at least two frames, we select the earliest layer $\ell^\star$ as our seed for three reasons: (i) full spatial resolution preserves fine-grained motion before downsampling, (ii) placing the cache earliest leaves the entire remaining network depth to turn raw feature differences into higher-level motion features, and (iii) when multiple early layers share the highest resolution, the earliest one typically has the fewest channels (smallest $b_\ell$), allowing the budget to hold a longer frame history. Whether this seed cache actually belongs to $X^\star$ is an empirical assumption of Theorem~\ref{thm:caa}, which we verify in Appendix~\ref{app: premise}.
We size the seed cache at layer~$\ell^\star$ to hold $K_\ell = \max(4, R_{\ell^\star})$ consecutive frames' features, or as many frames as will fit in the remaining budget if fewer (Algorithm~\ref{alg:caa}). If reading all $K_\ell$ frames stays within our half-channel cap, we tap every cached frame; otherwise, we tap up to $8$ frames evenly spaced across the $K_\ell$ cached frames.

\textbf{Step 3: Allocating the remaining budget.}
We spend any remaining budget greedily across the non-seed convolutional layers $\ell \ne \ell^\star$ (Algorithm~\ref{alg:caa}). Each remaining layer is offered a short cache holding compressed features from up to $4$ consecutive frames, ranked by its Step-1 cumulative probe gain (at $4$ lags) divided by its byte cost. We iterate down this ranking and cache up to $4$ consecutive lags per layer (or as many as fit in the remaining budget, provided at least two fit), tapping every cached lag. Deeper layers cache at most $4$ lags rather than their full reach for two reasons: (i) deeper channels encode richer, more specialized features than early layers, so overwriting half of them would discard valuable current-frame information, and (ii) deep features already integrate a large spatial receptive field, so a few recent lags suffice to capture their temporal change. Two things are worth noting. First, Step 3 uses the probe only to rank the caches by gain per byte, so only the order matters and not the exact gain values. Second, cache costs differ by up to $8\times$ across layers while the gains usually differ by less than $2\times$, so the cost largely sets the order and the gain mostly decides between caches of similar cost. The allocation is therefore robust to errors in the gain, which is only an approximate estimate of the objective. Now that we have identified the problem as an approximate submodular knapsack problem (exact details described in Appendix~\ref{app: gamma}) and designed an algorithm for it, we proceed to empirically show the efficacy of our theoretical principles.

\begin{algorithm}[t]
\caption{Cache allocation algorithm (CAA).}
\label{alg:caa}
\footnotesize
\begin{algorithmic}[1]
\Require Trained model $M$; held-out training videos; cache budget $B$
\Ensure Convolutional layer caches $(w_\ell, K_\ell, T_\ell)$ for selected layers $\ell$, and the FC slot cache ($S{=}32, d{=}16$)
\State $B_{\mathrm{rem}} \gets B - S \times d$ \Comment{allocate FC slot cache}
\Step{Step 1: Measure each layer's temporal reach}
\ForAll{layers $\ell$ of $M$}
  \State $R_\ell, G_\ell \gets \textsc{LinearProbe}(M, \ell)$ \Comment{reach $R_\ell$ and gain $G_\ell$}
  \State $w_\ell \gets \max(1, \lfloor C_\ell / 16 \rfloor)$ \Comment{compressed channel width per lag}
  \State $b_\ell \gets w_\ell H_\ell W_\ell$ \Comment{bytes per lag (at 8-bit precision)}
\EndFor
\Step{Step 2: Allocate the seed cache}
\State $\ell^\star \gets \arg\max_{\ell \,:\, B_{\mathrm{rem}} \ge 2 b_\ell} H_\ell W_\ell$ \Comment{earliest highest-res layer}
\State $K_{\ell^\star} \gets \min\!\big(\lfloor B_{\mathrm{rem}} / b_{\ell^\star} \rfloor,\, \max(4, R_{\ell^\star})\big)$ \Comment{seed cache length}
\State $k_{\max} \gets \lfloor C_{\ell^\star} / (2 w_{\ell^\star}) \rfloor$ \Comment{max taps under half-channel cap}
\State $T_{\ell^\star} \gets \min(K_{\ell^\star}, k_{\max}) \text{ lags evenly spaced in } \{1, \dots, K_{\ell^\star}\}$
\State $B_{\mathrm{rem}} \gets B_{\mathrm{rem}} - K_{\ell^\star} b_{\ell^\star}$
\Step{Step 3: Allocate the remaining budget}
\ForAll{layers $\ell \ne \ell^\star$ sorted by decreasing $G_\ell / b_\ell$}
  \State $K_\ell \gets \min\!\big(4,\, \lfloor B_{\mathrm{rem}} / b_\ell \rfloor\big)$ \Comment{non-seed cache length}
  \State \textbf{if} $K_\ell \ge 2$ \textbf{then} $T_\ell \gets \{1, \dots, K_\ell\}$;\ $B_{\mathrm{rem}} \gets B_{\mathrm{rem}} - K_\ell b_\ell$
\EndFor
\State \Return $(w_\ell, K_\ell, T_\ell)$ for all cached layers $\ell$, and the FC slot cache
\end{algorithmic}
\end{algorithm}

\begin{table*}[t]
\centering
\small
\setlength{\tabcolsep}{3.5pt}
\renewcommand{\arraystretch}{1.15}
\begin{tabular}{@{}lcccccccccc@{}}
  \toprule
  & & & \multicolumn{2}{c}{\bfseries Active speaker} & \multicolumn{2}{c}{\bfseries IPN Hand} & & & & \\
  \cmidrule(lr){4-5}\cmidrule(lr){6-7}
  \resultheading{Model} & \resultheading{Causal} & \resultheading{Memory\\(kB)} &
  \resultheading{AVA\\mAP} & \resultheading{Ego4D\\mAP} & \resultheading{6-cl.\\mAP} & \resultheading{13-cl.\\mAP} &
  \resultheading{EgoExo4D\\top-1} & \resultheading{MERL\\mAP} & \resultheading{Jester\\mAP} & \resultheading{Thymio\\AUC} \\
  \midrule
  Conv(2+1)D / LR-ASD~\cite{liao2025lr} & & 4,214 & \textbf{81.14} & \textbf{41.04} & \textbf{74.35} & \textbf{58.13} & \textbf{55.40} & \textbf{82.56} & \textbf{79.10} & 82.86 \\
  3D-ShuffleNetV1 0.5$\times$~\cite{kopuklu2019resource} & & 1,464 & 72.70 & 28.50 & 45.40 & 33.32 & 52.06 & 71.79 & 72.68 & 82.03 \\ %
  3D-MobileNetV2 0.45$\times$~\cite{kopuklu2019resource} & & 3,098 & 74.60 & 24.57 & 51.27 & 36.17 & 51.87 & 74.81 & 74.49 & \textbf{84.35} \\ %
  \midrule
  Conv2D & $\checkmark$ & 378 & 53.79 & 28.61 & 12.25 & 6.06 & 49.74 & 44.34 & 14.03 & 72.75 \\
  Online TSM~\cite{lin2022tsmedge} $1\times C/4$ & $\checkmark$ & 444 & 71.48 & 32.51 & 33.25 & 16.72 & 54.57 & 70.11 & 37.05 & 79.09 \\
  TaFeDs + CAA (ours) & $\checkmark$ & 444 & \textbf{80.68} & \textbf{40.47} & \textbf{92.50} & \textbf{79.11} & 58.00 & \textbf{74.90} & \textbf{96.16} & 82.78 \\
  TaFeDs + CAA, int8 (ours) & $\checkmark$ & \textbf{444} & 80.48 & 40.30 & 92.47 & 79.04 & \textbf{58.01} & 74.61 & 96.14 & \textbf{82.82} \\ %
  \bottomrule
\end{tabular}
\caption{The comparison between baselines and TaFeDs on 8 different datasets. Memory is the total 8-bit memory measured on the six-class IPN task (model parameters plus peak activation memory plus state), but remains roughly the same on almost all the datasets, and is subject to input and output dimensions (exact values in Table~\ref{tab:memory-all}). 
AVA and Ego4D report validation mAP of the speaking class, IPN and MERL test mAP over the gesture or action classes, EgoExo4D validation top-1, Jester validation mAP, Thymio the test AUC averaged over the known cells. 
}
\label{tab:main}
\end{table*}

\section{Experiments}
\subsection{Setup}
\label{sec:setup}
\textbf{Datasets}: We evaluate our approach across four distinct perception tasks: active speaker detection (AVA~\cite{gu2018ava}, Ego4D~\cite{grauman2022ego4d}), gesture recognition (IPN Hand~\cite{benitez2021ipn}, Jester~\cite{materzynska2019jester}), online keystep/action recognition (Ego-Exo4D~\cite{grauman2024ego}, MERL Shopping~\cite{singh2016multi}), and obstacle prediction (Thymio recordings~\cite{nava2019learning}; Appendix~\ref{app:training}). We curated this suite of benchmarks to provide a diverse evaluation across various embedded vision scenarios, ranging from gesture-based interactions in smartglasses to spatial navigation in micro-robotics. These tasks serve as strong, representative challenges for resource-constrained platforms. Furthermore, we selected these specific datasets because they demonstrate that ultra-compact models can still achieve deployment-viable performance across varied domains. 

\textbf{Metrics}: We evaluate performance using mean average precision (mAP), top-1 accuracy, or AUC, as dictated by standard dataset protocols. To quantify efficiency, we report model parameter count and total memory footprint (parameters + PAM + cache) where PAM stands for peak activation memory which is defined as the maximum input+output activation memory footprint during a layer-wise forward pass. To reflect on-device deployment, memory metrics are reported in kilobytes (kB) assuming an 8-bit near lossless quantization for both weights and activations. While our primary accuracy comparisons use floating-point evaluations (precision details in Appendix~\ref{app:training}), the fully quantized INT8 performance of TaFeDs is provided in Table~\ref{tab:main}.

\textbf{Assumptions}: Throughout this work, a \emph{frame} defines a single execution step of the streaming model (comprising one input processed, one cache update, and one prediction emitted). Consequently, all lags, taps, and slots are counted in frames. The hardware-constrained cache budget $B$ is empirically set to 25\% of the network's parameter footprint, ensuring that the cache scales proportionally without dominating the total memory capacity. The learned write heads and the FC cache add their own weights, about 5\% of the Conv2D parameters on the reference network, which are counted separately and included in the total memory. All CAA hyperparameters are fixed once and applied unchanged across every network and dataset: (1) each cached convolutional layer stores $w_\ell = \max(1, \lfloor C_\ell/16 \rfloor)$ channels per lag, alongside a fixed FC slot cache ($S{=}32, d{=}16$); (2) cache reads overwrite at most half of a layer's channels, capping each layer at $8$ taps; (3) non-seed caches in Step~3 store up to $4$ lags; and (4) Step~1's linear probe uses a $5$\,mAP signal threshold and a $60\%$ saturation threshold.

\textbf{Baselines}: We evaluate against two classes of baselines. For memory efficiency, we compare against 2D convolutions and TSM~\cite{lin2019tsm}. Despite exceeding our 0.5MB budget, we use the vision-only (2+1)D convolution from LR-ASD~\cite{liao2025lr}, alongside 3D-ShuffleNetV1 0.5$\times$ and 3D-MobileNetV2 0.45$\times$~\cite{kopuklu2019resource} to provide a benchmark for performance. Note that this extreme 0.5MB limit severely restricts the pool of viable architectural baselines. Additionally, a separate table compares against unconstrained state-of-the-art (SOTA) models, encompassing LR-ASD~\cite{liao2025lr} (AVA), SPELL~\cite{min2022intel} (Ego4D), ResNeXt-101~\cite{kopuklu2019resource} (Jester), ResNeXt-101~\cite{benitez2021ipn} (IPN), MSN~\cite{singh2016multi,lea2017temporal} (MERL), and LeNet~\cite{nava2019learning} (Thymio).

\textbf{Training}: We train our models for 40 epochs on AVA, IPN, Jester, MERL, and Thymio, and 100 epochs on EgoExo4D. Models evaluated on Ego4D are fine-tuned for 25 epochs from AVA checkpoints. Optimization is performed using AdamW for AVA, Adam for Ego4D, and SGD with warmup and cosine decay for the other datasets. All evaluations report final-epoch checkpoints. Dataset-specific settings covering inputs, data augmentation, optimization are provided in Appendix~\ref{app:training}.
\subsection{Results}
\label{sec:main-results}
Table~\ref{tab:main} presents a comprehensive comparison of 6 vision-only architectures across 8 benchmarks. The baselines include 3 non-causal models, which leverage a bidirectional temporal window, and 3 causal models sharing an identical Conv2D backbone but differing solely in their temporal caching mechanisms. Notably, TaFeDs equipped with the CAA layout achieves state-of-the-art causal performance across all datasets. Furthermore, it surpasses the heavier non-causal Conv(2+1)D baseline on IPN, EgoExo4D, and Jester, and remains within 1.0 point of it on AVA, Ego4D, and Thymio, despite requiring only a tenth of the memory footprint. MERL takes a hit due to causality (see Table~\ref{tab:sota}).

Table~\ref{tab:main} also validates the fidelity of our 8-bit memory accounting via empirical quantization. We apply static INT8 post-training quantization, using per-output-channel weights and per-tensor activations calibrated over 64 training windows without subsequent fine-tuning. This rigorous quantization strategy degrades the FP32 performance by at most 0.29 points, and even yields marginal improvements in two scenarios. Because the cached frames are strictly stored and accessed in INT8 format, the reported memory values precisely correspond to the executable quantized models, confirming that our 8-bit memory formulation is both accurate and practically viable.

\begin{table}[t]
\centering
\footnotesize
\setlength{\tabcolsep}{1.8pt}
\renewcommand{\arraystretch}{1.05}
\resizebox{\linewidth}{!}{%
\begin{tabular}{@{}cc ccccc@{}}
  \toprule
  \textbf{Dataset} & \textbf{Metric} & \textbf{Model} & \textbf{\#Params} & \textbf{Memory} & \textbf{Savings} & \textbf{Result} \\
  & & & \textbf{(M)} & \textbf{(MB)} & & \textbf{(\%)} \\
  \midrule
  AVA    & mAP   & LR-ASD~\cite{liao2025lr} & 0.84 & 4.65 & \multirow{2}{*}{3.73$\times$} & \textbf{93.96} \\
         &       & TaFeDs & 0.80 & 1.25 & & 91.64 \\ %
  \midrule
  Ego4D  & mAP   & SPELL~\cite{min2022intel} & 22.46 & 29.07 & \multirow{2}{*}{44.13$\times$} & \textbf{60.70} \\
         &       & TaFeDs & 0.44 & 0.66 & & 60.04 \\ %
  \midrule
  Jester & top-1 & ResNeXt-101~\cite{kopuklu2019resource} & 47.58 & 52.39 & \multirow{2}{*}{2.41$\times$} & 94.89 \\
         &       & TaFeDs & 21.40 & 21.78 & & \textbf{95.16} \\
  \midrule
  IPN 13-cl. & top-1 & ResNeXt-101~\cite{benitez2021ipn} & 47.57 & 57.20 & \multirow{2}{*}{2.63$\times$} & 86.32 \\
         &       & TaFeDs & 21.39 & 21.78 & & \textbf{91.92} \\
  \midrule
  MERL   & mAP   & MSN~\cite{singh2016multi,lea2017temporal} & 540.44 & 546.87 & \multirow{2}{*}{1232.22$\times$} & \textbf{81.90} \\
         &       & TaFeDs & 0.23 & 0.44 & & 81.44 \\
  \midrule
  Thymio & AUC   & LeNet~\cite{nava2019learning} & 0.21 & 0.27 & \multirow{2}{*}{0.91$\times$} & 73.44 \\ %
         &       & TaFeDs & 0.22 & 0.30 & & \textbf{82.06} \\ %
  \bottomrule
\end{tabular}%
}
\caption{SOTA published non-causal models (which do not need extensive pre-training) compared against TaFeDs (non-causal). Parameters are in millions and memory is the total 8-bit memory in MB. Memory of the published models is computed by us from their code or paper at each model's own clip length. Published MERL numbers are mAP at the segment midpoint.
}
\label{tab:sota}
\end{table}
Table~\ref{tab:sota} evaluates TaFeDs against published SOTA models that train from scratch or use standard initializations. (EgoExo4D and IPN 6-class are excluded as they use custom splits, detailed in Appendix~\ref{app:training}). These comparisons are presented separately from Table~\ref{tab:main} to account for the highly variable memory footprints of the unconstrained SOTA baselines. Only AVA and Ego4D use audio input along with the visual input. For these evaluations, we scale the Conv2D backbones of TaFeDs to ensure their parameter counts remain strictly below those of the SOTA baselines, except for Thymio where the baseline LeNet~\cite{nava2019learning} is already a compact Conv2D model. TaFeDs matches or exceeds SOTA accuracy across almost all tasks while yielding substantial memory savings of 2.4$\times$ to 1200$\times$. For Thymio, where memory reduction over the LeNet baseline is structurally infeasible, TaFeDs instead provides an 8.6-point AUC gain at a near-identical memory cost. Beyond establishing SOTA competitiveness, this evaluation verifies that the TaFeDs caching mechanism remains highly effective when scaled to budgets exceeding 0.5MB.

Table~\ref{tab:components} deconstructs the performance contributions of the three TaFeDs components incrementally on the AVA dataset, maintaining the strict cache budget from Table~\ref{tab:main}. Without any of our contributions, the network reduces to the TSM baseline (71.48 mAP). Applying the CAA to strategically allocate cache layers, frame histories, and read taps immediately without additional memory elevates the performance to 77.89 mAP. Augmenting this with the learned write head, which optimally compresses each stored frame via a $1{\times}1$ convolution, yields a 1.91 mAP boost. The addition of the FC slot cache provides the final 0.88 mAP gain, culminating in the 80.68 mAP result. While all three components are useful, the structural allocation dictated by the CAA delivers the most significant performance gain.

\begin{table}[t]
\centering
\footnotesize
\begin{tabular}{@{}cccc@{}}
  \toprule
  CAA cache & Learned write & FC slot & AVA mAP \\
  \midrule
   &  &  & 71.48 \\
  $\checkmark$ &  &  & 77.89 \\
  $\checkmark$ & $\checkmark$ &  & 79.80 \\
  $\checkmark$ & $\checkmark$ & $\checkmark$ & \textbf{80.68} \\
  \bottomrule
\end{tabular}
\caption{Components of TaFeDs added one at a time on AVA~\cite{gu2018ava} (video-only, validation mAP).
}
\label{tab:components}
\end{table}

\section{Discussion}
\subsection{Interpretability of the Temporal Cache}
To understand the representations learned by the TaFeDs cache, we conduct a spatial masking analysis on the IPN Hand dataset to isolate the features driving model efficacy. We evaluate two masking conditions: global masking (applied to all frames) and cache-only masking (applied exclusively to historical frames stored in the cache, leaving the current input frame intact).

As detailed in Table~\ref{tab:ipn-cache-analysis}, globally masking the hand region degrades TaFeDs performance from 92.50\% to 19.37\% mAP, whereas masking the non-hand (background) region preserves 88.98\% mAP. More crucially, under the cache-only intervention, masking the hand in the historical frames drastically reduces performance to 21.11\%, despite the model having full access to the unmasked current frame. Conversely, retaining \emph{only} the hand region in the cache preserves 87.71\% mAP. This demonstrates that the TaFeDs cache does not merely buffer raw temporal states; rather, it selectively extracts and retains task-critical spatial semantics (the hand), which act as the primary driver of the observed temporal performance gains. As expected, the memoryless Conv2D baseline remains statically bounded at 12.25\% across both cache interventions.

\subsection{Allocation Dynamics and Submodularity}
The empirical success of TaFeDs across diverse architectures underscores the generalization of our cache allocation algorithm over naive greedy strategies. Because the objective function governing temporal reach exhibits submodular characteristics, a standard gain-per-byte (GPB) allocation risks exhausting the strict memory budget on inexpensive, deeper layers before allocating a crucial, high-resolution early cache. By analytically enforcing a primary ``seed'' cache (Step 2) prior to greedy distribution (Step 3), the CAA circumvents this sub-optimal local minimum. This structurally ensures that the network retains sufficient foundational spatial fidelity before attempting to propagate semantic states, validating our theoretical formulation.

\subsection{Limitations and Future Work}
While TaFeDs demonstrates state-of-the-art performance within extreme memory envelopes (<0.5MB), we acknowledge some limitations and provide areas where it can be improved. First, the models are trained from scratch to enable the Conv2D model to get accustomed to the TaFeDs cache. This currently prevents us from deploying our models on complex datasets which need extensive pre-training. A natural extension would hence answer the question: how can one take a pre-trained Conv2D model, add the TaFeDs cache, and finetune it to perform well on new tasks (an approach that would help us perform well on EgoExo4D). Second, the probe scores each layer by its mAP gain on frozen features. Theorem 1 applies to the CAA when the probe ranks caches in the same order as their trained gain per byte, and when the seed cache belongs to the optimal allocation, which cannot be fully satisfied by the current probe. Designing a training-free probe that provably satisfies both is an open problem, and solving it would give CAA the guarantee of the theorem directly.
Third, our hardware assumptions evaluate near lossless 8-bit quantization for weights and activations. Pushing towards ultra-low precision regimes (e.g., 4-bit or binary quantization) may introduce compound quantization errors across the recurrent temporal cache reads, necessitating joint cache-quantization training techniques. Or better, one can choose different precisions for caches of different layers, thus improving the utilization of each bit. Implementation on real hardware and co-optimizing with it is also a good next step for this work.

\begin{table}[t]
\centering
\centering
\small
\setlength{\tabcolsep}{3pt}
\renewcommand{\arraystretch}{1.15}
\begin{tabular}{@{}lrr@{}}
  \toprule
  \resultheading{Condition} & \resultheading{Conv2D\\mAP (\%)} & \resultheading{TaFeDs\\mAP (\%)} \\
  \midrule
  Original & 12.25 & 92.50 \\ %
  All frames: hand masked & 5.54 & 19.37 \\
  All frames: non-hand masked & 10.36 & 88.98 \\
  Cache: hand masked & 12.25 & 21.11 \\
  Cache: non-hand masked & 12.25 & 87.71 \\
  \bottomrule
\end{tabular}
\caption{IPN masking and cache interventions on the networks of Table~\ref{tab:main} (TaFeDs + CAA). Cache masks leave the current input frame intact.
}
\label{tab:ipn-cache-analysis}
\end{table}

\section{Conclusion}
\label{sec:conclusion}
In this work, we addressed the challenge of temporal video perception under extreme on-device memory constraints. We introduced Tapped Feature Delays (TaFeDs), an architecture that maintains a rolling, layer-wise cache of task-critical historical features. To navigate the intractable search space of cache configurations, we formulated the theoretically grounded cache allocation algorithm (CAA) to optimize memory distribution. Across eight datasets, TaFeDs outperforms memory-efficient baselines by a median gain of 8.6 points. Crucially, it matches the accuracy of unconstrained temporal models while reducing the memory footprint by approximately $9\times$. Ultimately, our approach demonstrates that robust, continuous video understanding is viable on strictly resource-limited edge devices.
\newpage

\bibliography{main}
\bibliographystyle{icml2026}

\clearpage
\setcounter{pagebeforesuppl}{\value{page}}
\clearpage
\setcounter{page}{1}
\maketitlesupplementary
\appendix

\section{Experimental Setup}
\label{app:training}
The recipes below cover only the reported results. Our small-model runs in Table~\ref{tab:main} use seed 49025 and final-epoch checkpoints.
Model inputs are $112\times112$ (for all except Thymio~\cite{nava2019learning} which uses $64\times80$), and evaluation is FP32 unless noted otherwise. Reported memory is an 8-bit deployment estimate; scores are not quantized-model evaluations except for the INT8 row in Table~\ref{tab:main}.

\textbf{Backbones.}
The reference network of Table~\ref{tab:main} is a six-layer Conv2D trunk. We do not use transformers for any of our tasks since they operate poorly in the ultra-low memory regime we are interested in (reasons detailed in Section~\ref{sec:intro}). Each layer is a convolution followed by batch normalisation and ReLU, with kernels of 5, 3, 5, 3, 5, 3 and 16, 32, 32, 64, 64, 128 channels (using ~\cite{liao2025lr} as reference). The first convolution has stride 2 and a max pool with $3\times3$ kernel size and stride-2 follows layers 2 and 4, so a $112\times112$ input gives feature maps of $56^2$, $56^2$, $28^2$, $28^2$, $14^2$ and $14^2$ cells. A global spatial max pool gives a 128-dimensional embedding per frame. Table~\ref{tab:backbones} lists the TaFeDs backbones of Table~\ref{tab:sota}. The audio-visual models add an audio encoder of six convolution layers over the MFCC map with 16, 32, 32, 64, 64, 128 channels, and a linear layer fuses the two 128-dimensional embeddings. The ResNet-34 is the standard 2D network applied per frame to $112\times112$ RGB input (a $7\times7$ stride-2 stem of 64 channels, a max pool, four stages of 3, 4, 6 and 3 basic blocks, average pooling), with one cache per residual block. The Thymio model keeps the LeNet of the dataset paper~\cite{nava2019learning}, three $3\times3$ convolutions each followed by ReLU and a $2\times2$ max pool and a 256-unit hidden layer, and adds the caches.

\begin{table}[H]
\centering
\small
\setlength{\tabcolsep}{3pt}
\renewcommand{\arraystretch}{1.15}
\begin{tabular}{@{}lllr@{}}
  \toprule
  \resultheading{Dataset} & \resultheading{Trunk} & \resultheading{Channels} & \resultheading{Params\\(M)} \\
  \midrule
  AVA        & Conv2D + audio   & 32, 64, 64, 96, 112, 128  & 0.80 \\
  Ego4D      & Conv2D + audio   & 16, 32, 32, 64, 64, 128   & 0.44 \\
  Jester     & ResNet-34        & 64, 128, 256, 512         & 21.40 \\
  IPN 13-cl. & ResNet-34        & 64, 128, 256, 512         & 21.39 \\
  MERL       & Conv2D           & 16, 32, 32, 64, 64, 128   & 0.23 \\
  Thymio     & LeNet            & 10, 10, 8                 & 0.22 \\
  \bottomrule
\end{tabular}
\caption{TaFeDs backbones of Table~\ref{tab:sota}. Channels are per layer of the six-layer visual Conv2D trunk or of the LeNet, and per stage for ResNet-34. The MERL model is the reference network.
}
\label{tab:backbones}
\end{table}

\textbf{AVA (reference recipe).}
We train for 40 epochs using AdamW (learning rate $10^{-3}$, weight decay $0.01$, epoch-wise decay $0.95$) and length-grouped batches of approximately 2,000 frames, truncated to the shortest sequence in each batch. Grayscale face sequences share a randomly chosen original, flipped, cropped, or rotated view; audio models additionally use 13-dimensional MFCCs from 16-kHz audio. Models use frame-level cross-entropy.
Cache ablations retain this recipe. We report epoch-40 validation mAP.

\textbf{IPN differences.}
We use the official train/test split: the six-gesture subset contains 889 training and 312 test clips, while the 13-gesture task retains all gesture classes. Models train from scratch on 32 RGB frames selected from a 64-frame bank spanning each trimmed gesture. We take 32 frames per gesture because the IPN Hand benchmark defines its models on 32-frame inputs of manually segmented gestures~\cite{benitez2021ipn}, and every model in Table~\ref{tab:main} for IPN receives the same 32 frames. Jester uses the same 32 frames, but there the sampling is close to a constant frame rate, since almost all of its clips last 32 to 40 frames at the native 12 fps (median 37). Training randomly selects one frame per adjacent pair, with four views per epoch; evaluation uses fixed, evenly spaced slots. Brightness/contrast augmentation replaces spatial transforms, avoiding flips that change gesture direction. We replace AdamW with SGD (momentum $0.9$, learning rate $0.03$, weight decay $10^{-4}$), five-epoch warmup and cosine decay, using batches of 16 clips, dropout $0.1$, and gradient clipping at 5. Frame-level cross-entropy uses inverse-square-root training-class weights. The final 30\% of gesture timestamps receive gesture labels; earlier frames receive ``none.'' This is done to reflect how models would detect gestures in real life applications like AI glasses---one can typically identify which gesture is being performed only when a significant portion (which we choose to be $70\%$ here) of it is completed. We report foreground mAP at epoch 40 with temporal state reset per clip; masking experiments reuse these checkpoints without retraining.

\textbf{IPN six-class task.}
The six-class task keeps six of the 13 IPN gestures, chosen before any training as three pairs of opposing motions: throw up and throw down, throw left and throw right, zoom in and zoom out. Every released interval of these six classes is retained and the official video split is unchanged, which gives 889 training clips from 148 videos (148 or 149 per class) and 312 test clips from 52 videos (52 per class). The input is the full RGB frame resized to $112\times112$, with no hand masks, optical flow or hand detector. The model has seven outputs, the six gestures and ``none.''

\textbf{EgoExo4D differences.}
The main table uses the online cooking-manipulation task, built from the official keystep annotations of the Cooking takes. It keeps the official split, 261 training and 80 validation takes with 823,498 ego-view frames at 5\,Hz. Every frame carries one of four action groups (get or retrieve, put away, add or pour, stir or mix) or a fifth label, ``other.'' A keystep joins an action group by the first words of its name in the official vocabulary, as listed in Table~\ref{tab:egoexo-online}, and every other annotated keystep takes ``other.'' Frames in an unannotated gap, frames covered by two different groups, and intervals flagged by a fixed text screen of the annotations, such as the out-of-scope ``Transfer,'' ``Toss'' and ``Stir fry'' keysteps, are ignored by the loss and by the metric. Nothing is relabelled. The input is a $112\times112$ RGB crop that follows the wearer's gaze from the released 2D eye-gaze tracks, the personalized track when a take has one and the general track otherwise. Each frame takes the latest gaze sample at or before its own timestamp and no older than 150\,ms, without interpolation or smoothing, so the crop never uses future gaze. A $224\times224$ window of the 448p video centred on that point, zero-padded at the image border, is downsampled to $112\times112$. A frame without a valid gaze sample uses the centre window and keeps its label. Models train for 100 epochs on 16,000 windows per epoch of 32 supervised frames preceded by 24 context frames, SGD with momentum 0.9, learning rate 0.03, weight decay $10^{-4}$, five warm-up epochs, horizontal flips, and report final-epoch validation top-1 over the labelled frames.

\begin{table}[H]
\centering
\small
\setlength{\tabcolsep}{3pt}
\renewcommand{\arraystretch}{1.15}
\begin{tabular}{@{}llrrr@{}}
  \toprule
  \resultheading{Label} & \resultheading{Name starts with} & \resultheading{Keysteps} & \resultheading{Train} & \resultheading{Val} \\
  \midrule
  Get or retrieve & Get              & 124 & 59,791  & 22,069 \\
  Put away        & Put away         & 86  & 11,091  & 3,475  \\
  Add or pour     & Add, Pour        & 117 & 99,754  & 36,048 \\
  Stir or mix     & Stir, Mix, Whisk & 18  & 75,543  & 26,084 \\
  Other           & any other        & --- & 266,849 & 84,294 \\
  \midrule
  Ignored         &                  &     & 107,903 & 30,597 \\
  \bottomrule
\end{tabular}
\caption{EgoExo4D online task: the five labels, the keysteps of the official vocabulary in each group and the 5\,Hz frames per split.
}
\label{tab:egoexo-online}
\end{table}

\textbf{Ego4D differences.}
AVA checkpoints are fine-tuned for 25 epochs using Adam (learning rate $10^{-4}$, no weight decay), retaining epoch-wise decay $0.95$. Native 30-fps records contain at most 300 frames; batches have a 1,800-frame budget. Cross-entropy uses class weights $[1,4]$; audio models add $0.4$ times visual-head loss.
Visual validation covers 472,297 correctly aligned frames; audio results use the 472,283 frames with real audio. We report final-epoch speaking-class AP.

\begin{table*}[t]
\centering
\small
\setlength{\tabcolsep}{5pt}
\renewcommand{\arraystretch}{1.15}
\begin{tabular}{@{}lrrrrrrrr@{}}
  \toprule
  \resultheading{Model} & \resultheading{AVA} & \resultheading{Ego4D} & \resultheading{IPN 6-cl.} & \resultheading{IPN 13-cl.} & \resultheading{EgoExo4D} & \resultheading{MERL} & \resultheading{Jester} & \resultheading{Thymio} \\
  \midrule
  Conv(2+1)D / LR-ASD & 4,212.4 & 4,212.4 & 4,213.8 & 4,214.8 & 4,213.6 & 4,213.7 & 4,216.6 & 2,056.4 \\
  3D-ShuffleNetV1 0.5$\times$ & 1,523.2 & 1,523.2 & 1,464.8 & 1,468.1 & 1,463.8 & 1,464.3 & 1,474.9 & 1,195.2 \\
  3D-MobileNetV2 0.45$\times$ & 3,254.1 & 3,254.1 & 3,098.8 & 3,107.8 & 3,096.3 & 3,097.5 & 3,125.7 & 2,825.3 \\
  \midrule
  Conv2D & 376.6 & 376.6 & 378.1 & 379.0 & 377.8 & 377.9 & 380.8 & 388.5 \\
  Online TSM $1\times C/4$ & 442.5 & 442.5 & 443.9 & 444.8 & 443.7 & 443.8 & 446.6 & 415.3 \\
  TaFeDs + CAA (ours) & 442.0 & 443.4 & 444.4 & 445.3 & 443.2 & 443.4 & 446.2 & 427.5 \\
  \bottomrule
\end{tabular}
\caption{Total 8-bit memory in kB of every network of Table~\ref{tab:main} on every task (model parameters plus peak activation memory plus state, batch size 1). AVA and Ego4D use grayscale $112\times112$ face crops, Thymio $64\times80$ RGB frames and the other tasks $112\times112$ RGB frames.
}
\label{tab:memory-all}
\end{table*}
\begin{table*}[t]
\centering
\small
\setlength{\tabcolsep}{5pt}
\renewcommand{\arraystretch}{1.15}
\begin{tabular}{@{}lccccccc@{}}
  \toprule
  \resultheading{Model} & \resultheading{Causal} & \resultheading{Memory\\(kB)} &
  \resultheading{AVA\\mAP} & \resultheading{IPN 6-cl.\\mAP} & \resultheading{EgoExo4D\\top-1} & \resultheading{MERL\\mAP} & \resultheading{Thymio\\AUC} \\
  \midrule
  Conv(2+1)D / LR-ASD~\cite{liao2025lr} & & 4,214 & 80.63 $\pm$ 0.63 & 73.01 $\pm$ 1.36 & 56.00 $\pm$ 1.21 & 82.45 $\pm$ 0.78 & 82.38 $\pm$ 0.44 \\
  \midrule
  Conv2D & $\checkmark$ & 378 & 53.82 $\pm$ 0.16 & 12.44 $\pm$ 0.65 & 50.69 $\pm$ 1.16 & 44.34 $\pm$ 0.25 & 72.26 $\pm$ 2.05 \\
  Online TSM~\cite{lin2022tsmedge} $1\times C/4$ & $\checkmark$ & 444 & 71.83 $\pm$ 0.53 & 33.68 $\pm$ 0.95 & 53.97 $\pm$ 0.89 & 70.66 $\pm$ 0.74 & 77.98 $\pm$ 2.14 \\
  TaFeDs + CAA (ours) & $\checkmark$ & 444 & 80.57 $\pm$ 0.32 & 92.08 $\pm$ 1.34 & 57.87 $\pm$ 0.14 & 75.33 $\pm$ 0.78 & 82.79 $\pm$ 0.68 \\
  \bottomrule
\end{tabular}
\caption{Mean and sample standard deviation over seeds 49025, 49026 and 49027, with the metrics and memory of Table~\ref{tab:main}. Seed 49025 is the run of Table~\ref{tab:main}.
}
\label{tab:seeds}
\end{table*}

\setcounter{dbltopnumber}{3}%
\begin{algorithm*}[t]
\caption{Cache Allocation Algorithm, full form of Algorithm~\ref{alg:caa}}
\label{alg:caa-full}
\footnotesize
\begin{algorithmic}[1]
\Require Trained model $M$ with resolution $H_\ell W_\ell$ and channels $C_\ell$ per layer; held-out training videos $\mathcal{D}$; cache budget $B$ (a quarter of the parameter bytes of $M$)
\Ensure Convolutional layer caches $(w_\ell, K_\ell, T_\ell)$ for selected layers $\ell$, and the FC slot cache ($S{=}32, d{=}16$)
\State $B_{\mathrm{rem}} \gets B - S \times d$ \Comment{allocate FC slot cache (512 bytes)}
\Step{Step 1: Measure each layer's temporal reach}
\ForAll{layers $\ell$ of $M$}
  \State $R_\ell, G_\ell \gets \textsc{LinearProbe}(M, \ell)$ \Comment{reach $R_\ell$ (saturation point or half-peak lag) and gain $G_\ell$ of a 4-lag cache}
  \State $w_\ell \gets \max(1, \lfloor C_\ell / 16 \rfloor)$ \Comment{compressed channel width per lag}
  \State $b_\ell \gets w_\ell H_\ell W_\ell$ \Comment{bytes per lag (at 8-bit precision)}
\EndFor
\Step{Step 2: Allocate the seed cache}
\State $\ell^\star \gets \arg\max_{\ell \,:\, B_{\mathrm{rem}} \ge 2 b_\ell} H_\ell W_\ell$, the earlier layer on ties \Comment{earliest highest-res layer that fits two lags}
\State $K_{\ell^\star} \gets \min\!\big(\lfloor B_{\mathrm{rem}} / b_{\ell^\star} \rfloor,\, \max(4, R_{\ell^\star})\big)$ \Comment{seed cache length; cached lags are consecutive, so every tap reads an exact lag}
\State $k_{\max} \gets \lfloor C_{\ell^\star} / (2 w_{\ell^\star}) \rfloor$ \Comment{max taps under half-channel cap}
\State $n \gets \min(K_{\ell^\star}, k_{\max})$ \Comment{number of taps}
\State $T_{\ell^\star} \gets \bigl\{\, 1 + \mathrm{round}\bigl(i\,(K_{\ell^\star}-1)/(n-1)\bigr) : i = 0, \dots, n-1 \,\bigr\}$ \Comment{$n$ lags evenly spaced in $\{1, \dots, K_{\ell^\star}\}$, all of them when $K_{\ell^\star} \le k_{\max}$}
\State $B_{\mathrm{rem}} \gets B_{\mathrm{rem}} - K_{\ell^\star} b_{\ell^\star}$
\Step{Step 3: Allocate the remaining budget}
\ForAll{layers $\ell \ne \ell^\star$ sorted by decreasing $G_\ell / b_\ell$} \Comment{probe gain of a 4-lag cache per byte}
  \State $K_\ell \gets \min\!\big(4,\, \lfloor B_{\mathrm{rem}} / b_\ell \rfloor\big)$ \Comment{non-seed cache length}
  \If{$K_\ell \ge 2$}
    \State $T_\ell \gets \{1, \dots, K_\ell\}$;\ $B_{\mathrm{rem}} \gets B_{\mathrm{rem}} - K_\ell b_\ell$ \Comment{every cached lag is tapped}
  \EndIf
\EndFor
\State \Return $(w_\ell, K_\ell, T_\ell)$ for all cached layers $\ell$, and the FC slot cache \Comment{the layout uses $B - B_{\mathrm{rem}}$ bytes}
\end{algorithmic}
\end{algorithm*}
\textbf{MERL differences.}
We use the official split of MERL Shopping, subjects 1 to 20 for training (60 videos), 21 to 26 for validation (18) and 27 to 41 for testing (28). Every frame carries one of the five actions or ``background,'' and the input is the full RGB frame resized to $112\times112$. Each epoch draws 8,000 training windows of 32, 48 or 64 supervised frames, taken at every second, third or fourth video frame and, for the causal models, preceded by 0, 8, 16 or 24 unsupervised context frames. Half of the windows are placed around the onset of an action of a uniformly drawn class and the rest start at a random frame. One horizontal flip, one random crop, scale and rotation (up to $10^\circ$) and one brightness, contrast and saturation jitter are applied to all frames of a window. Optimization follows IPN (SGD with momentum $0.9$, learning rate $0.03$, batches of 16 windows, cosine decay, gradient clipping at 5, inverse-square-root class weights) with weight decay $5\times10^{-4}$, dropout $0.3$, and five warm-up epochs for TaFeDs and two for the other models. Evaluation streams every test video once at every third frame with the temporal state carried throughout, and we report the test mAP over the five actions at epoch 40.

\textbf{Jester differences.}
We use the official split, 118,562 training and 14,787 validation clips, and the 27 classes plus ``none.'' The protocol is that of IPN: 32 frames per clip at $112\times112$, one random frame from each of 32 equal segments in training and evenly spaced frames in evaluation, with the final 30\% of each clip labelled with its class and the earlier frames ``none.'' The optimizer, class weights, dropout and brightness/contrast augmentation are those of IPN, with one view of every clip per epoch and no flips. The 3D-MobileNetV2 run uses 16-bit mixed precision. We report the validation mAP over the 27 classes at epoch 40 with temporal state reset per clip.

\textbf{Thymio differences.}
The Thymio task~\cite{nava2019learning} predicts from each camera frame whether an obstacle lies ahead of each of the robot's five front proximity sensors at each of 31 distances from 0 to 30\,cm, which gives 155 binary cells per frame. Every cell is labelled obstacle, free or unknown in the released data. We train on the first nine of the eleven recordings (48,908 frames) and test on the last two (11,119 frames). The input is the $64\times80$ RGB frame. The six-layer networks replace global pooling by a $1\times1$ convolution to 8 channels followed by a linear layer on the flattened map, and the 3D comparators apply a linear layer to their flattened final feature map. Each epoch draws 700 windows of 64 consecutive frames uniformly over the training frames. A horizontal flip that also mirrors the sensor columns, brightness/contrast jitter and a grayscale conversion with probability $1/3$ are each applied to a whole window. The loss is the binary cross-entropy over the known cells of every frame, and the optimizer is that of IPN with batches of 16 windows. Evaluation streams each test recording once with the temporal state carried throughout. We report, at epoch 40, the AUC of each cell over the frames where it is known, averaged over the cells that hold both labels in the test recordings.

\textbf{Post-training quantization (Table~\ref{tab:main}).}
Static INT8 quantization of the trained FP32 checkpoints, with no fine-tuning: batch normalization is folded into the convolutions, weights are INT8 symmetric per output channel, activations are UINT8 affine per tensor with ranges from a min/max observer. The observer runs on 64 training windows or clips (8 length-grouped batches on AVA, 16 clips on Ego4D, 32 windows on Thymio), drawn with a fixed seed. Everything an INT8 graph would hold is quantized, including the frames written to the cache, the concatenation after the cache read, the FC cache slots, the pooled embedding and the logits. Evaluation is the same streaming or clip protocol as the FP32 row, on the same split.

\section{Algorithm details}
\label{app:caa}
\subsection{Pseudo Code}
Algorithm~\ref{alg:caa-full} is the full form of Algorithm~\ref{alg:caa}, followed by pseudo-code for its functions. All of them run once on the frozen features of the trained Conv2D, and no cache is trained to set a layout. $F_\ell(t)$ is the feature map after the convolution, normalisation and ReLU of layer $\ell$ on frame $t$, $\bar F_\ell(t)$ is its spatial mean per channel ($C_\ell$ values), and $\mathrm{pool}_{4\times4}|F_\ell(t) - F_\ell(t-k)|$ is the motion magnitude per channel and $4{\times}4$ cell at lag $k$. The constants are $\theta_{\mathrm{sig}} = 0.05$ (the probe has signal when its best gain reaches five mAP points), $\theta_{\mathrm{sat}} = 0.6$ (the reach is the shortest store with 60\% of the saturated gain), the stride $s$ of the probed frames (3 frames on IPN and MERL, 1 on AVA), the lag ladder $\mathcal{K} = \{1, 2, 4, 8, 16, 32, 64\}$ of the cumulative probe and the single lags $\mathcal{P} = \{1, 2, 3, 4, 6, 8, 12, 16, 24, 32, 48, 64\}$ of the pair probe. A probe with lags up to $k$ uses only the frames $t \ge k$ of each video, and in the model every cache starts at zero at the start of a sequence. The gain $G_\ell$ of Algorithm~\ref{alg:caa} is $G_\ell(D)$ with $D = 4$, the probe gain of a 4-frame store at layer $\ell$.

\begin{algorithmic}[1]
\Function{LinearProbe}{$M, \ell$}
  \ForAll{videos $v$ in $\mathcal{D}$}
    \ForAll{frames $t = 0, s, 2s, \dots$ of $v$}
      \State $F_\ell(t) \gets$ output of layer $\ell$ of $M$ on frame $t$
    \EndFor
  \EndFor
  \State $G, g \gets \textsc{ProbeGain}(F_\ell, \mathcal{D})$ \Comment{$G(K)$ is the gain of the lags up to $K$ and $g(k)$ the gain of the single lag $k$.}
  \If{$\max_{K \in \mathcal{K}} G(K) \ge \theta_{\mathrm{sig}}$} \Comment{Cumulative gain > threshold: read its saturation point.}
    \State $R_\ell \gets \max\bigl(2,\ \min\{K \in \mathcal{K} : G(K) \ge \theta_{\mathrm{sat}} \max_{K'} G(K')\}\bigr)$
  \Else \Comment{Cumulative gain < threshold: read the single-lag curve.}
    \State $R_\ell \gets \max\bigl(2,\ \textsc{HalfPeakLag}(g)\bigr)$
  \EndIf
  \State \Return $R_\ell,\ G(4)$ \Comment{$G_\ell = G(4)$ is the gain of a 4-lag cache.}
\EndFunction
\Statex
\Function{ProbeGain}{$F_\ell, \mathcal{D}$}
  \State split the videos of $\mathcal{D}$ into a fitting set and a held-out set
  \State $X_0(t) \gets \bar F_\ell(t)$ standardised per feature
  \State $g_0 \gets \textsc{RidgeScore}(X_0)$ \Comment{This is the score of the current frame alone.}
  \ForAll{$K \in \mathcal{K}$}
    \State $X_K(t) \gets \bigl[\,\bar F_\ell(t),\ \mathrm{pool}_{4\times4}|F_\ell(t) - F_\ell(t-k)|\ \text{for } k \in \mathcal{K},\ k \le K\,\bigr]$ standardised
    \State $G(K) \gets \textsc{RidgeScore}(X_K) - g_0$
  \EndFor
  \ForAll{$k \in \mathcal{P}$}
    \State $X_k(t) \gets \bigl[\,\bar F_\ell(t),\ \mathrm{pool}_{4\times4}|F_\ell(t) - F_\ell(t-k)|\,\bigr]$ standardised
    \State $g(k) \gets \textsc{RidgeScore}(X_k) - g_0$
  \EndFor
  \State \Return $G, g$
\EndFunction
\Statex
\Function{RidgeScore}{$X$}
  \State choose $\lambda \in \{10^{-3}, 10^{-2}, 10^{-1}, 1\}$ on the held-out set
  \State $W \gets (X^\top X + \lambda n I)^{-1} X^\top Y$ on the fitting set \Comment{$Y$ holds the one-hot labels of the $n$ fitting frames.}
  \State \Return mean average precision of $XW$ over the foreground classes on the held-out set
\EndFunction
\Statex
\Function{HalfPeakLag}{$g$}
  \State $g^\star \gets \max_{k \in \mathcal{P}} g(k)$;\quad $R \gets 0$
  \ForAll{$k \in \mathcal{P}$ in increasing order} \Comment{The first run of lags that carry half the peak gain is followed to its end.}
    \If{$g(k) \ge g^\star / 2$}
      \State $R \gets k$
    \ElsIf{$R > 0$}
      \State \textbf{break}
    \EndIf
  \EndFor
  \State \Return $R$
\EndFunction
\end{algorithmic}

The probe estimates each layer's temporal reach much as neuroscience identifies a neuron's receptive field, by regularized linear regression from natural stimuli to its responses~\cite{sharpee2013computational}. Choosing which delays to store under a byte budget mirrors sparse FIR filter design, where greedy tap selection under a quadratic constraint is often optimal~\cite{wei2012sparse}.

\subsection{Ablations}
Table~\ref{tab:seeds} repeats the runs of Table~\ref{tab:main} at three seeds on five datasets. We choose these five datasets to maximize diversity of tasks given the limited compute. The performance gains remain almost the same as Table~\ref{tab:main}, which implies our method shows statistically significant improvements over Online TSM and statistically similar performance to Conv(2+1)D on almost all datasets.

\newpage

\section{The seeded greedy: statement, proofs and premise}
\label{app:theorem}
\subsection{Proof}
\label{app: full proof}
\paragraph{Setting.}
A finite menu $V$ of stores; store $i$ costs $c_i > 0$ bytes, a set $X \subseteq V$ is feasible if $c(X) = \sum_{i \in X} c_i \le B$. For CAA the menu is $V = \{s\} \cup \{d_\ell : \ell \ne \ell^\star\}$: the Step~2 store $s = (\ell^\star, K)$ of cost $K b_{\ell^\star}$ and one $D$-frame store $d_\ell$ per remaining layer, of cost $D b_\ell$. The value $f : 2^V \to \mathbb{R}_{\ge 0}$ is the expected accuracy of the trained layout over training runs, with $f(\emptyset) = 0$ after subtracting the cache-free network, and we assume it is monotone. Each reported score is a single trained run and estimates $f$ up to seed variation. Gains are $\Delta(i \mid X) = f(X \cup \{i\}) - f(X)$ and $\Delta(A \mid X) = f(X \cup A) - f(X)$. Following Das and Kempe~\cite{das2011submodular}, the submodularity ratio of $f$ over a family $\mathcal F$ of pairs $(X, A)$ with $\Delta(A \mid X) > 0$ is
\[
\gamma_{\mathcal F} = \min_{(X, A) \in \mathcal F} \frac{\sum_{i \in A} \Delta(i \mid X)}{\Delta(A \mid X)},
\]
so $\gamma \ge 1$ for a submodular $f$. \emph{Cost-benefit greedy} from a start set: repeatedly add the store $i \notin X$ with the largest $\Delta(i \mid X)/c_i$ among those that still fit, until none fits; $\mathrm{SG}(s)$ starts from $\{s\}$ and $G^0$ from $\emptyset$. CAA follows $\mathrm{SG}(s)$ with $s$ the finest-layer store of Step~2.

\begin{lemma}[greedy with a budget]\label{lem:greedy}
Run the greedy from $\emptyset$. Let $g_1, \dots, g_t$ be the stores added before the first round $t{+}1$ in which the best-ratio store $g_{t+1}$ does not fit, $G_j = \{g_1, \dots, g_j\}$, $X^\star$ an optimal feasible set, and $\gamma$ the ratio over the pairs $(G_j, X^\star \setminus G_j)$, $0 \le j \le t$. Then $f(G_t \cup \{g_{t+1}\}) \ge (1 - e^{-\gamma}) f(X^\star)$.
\end{lemma}
\begin{proof}
Fix $j \le t{+}1$ and put $\Delta_j = \Delta(g_j \mid G_{j-1})$. Every $o \in X^\star \setminus G_{j-1}$ was still available and $g_j$ had the best ratio among all remaining stores, so $\Delta(o \mid G_{j-1}) \le c_o \Delta_j / c_{g_j}$. By monotonicity and the definition of $\gamma$,
\begin{align*}
f(X^\star) - f(G_{j-1}) &\le \Delta(X^\star \setminus G_{j-1} \mid G_{j-1}) \\
&\le \frac{1}{\gamma} \sum_o \Delta(o \mid G_{j-1})
\le \frac{\Delta_j}{\gamma\, c_{g_j}} \sum_o c_o \\
&\le \frac{B}{\gamma\, c_{g_j}}\, \Delta_j .
\end{align*}
With $r_j = f(X^\star) - f(G_j)$ this is $r_j \le (1 - \gamma c_{g_j}/B)\, r_{j-1}$. If $r_j \le 0$ for some $j \le t{+}1$, then $f(G_{t+1}) \ge f(G_j) \ge f(X^\star)$ by monotonicity and the claim holds. Otherwise every $r_j > 0$, so every factor is positive, and
\begin{align*}
r_{t+1} &\le \prod_{j=1}^{t+1} \Bigl(1 - \frac{\gamma c_{g_j}}{B}\Bigr) f(X^\star) \\
&\le \exp\Bigl(-\frac{\gamma}{B} \sum_{j=1}^{t+1} c_{g_j}\Bigr) f(X^\star) < e^{-\gamma} f(X^\star),
\end{align*}
because $g_{t+1}$ did not fit, so $\sum_{j \le t+1} c_{g_j} > B$.
\end{proof}
The greedy's output contains $G_t$ (it skips $g_{t+1}$ and continues with the stores that fit), so with $\delta = \Delta(g_{t+1} \mid G_t)$ it is worth at least $(1 - e^{-\gamma}) f(X^\star) - \delta$. This is the budgeted-coverage argument of Khuller, Moss and Naor~\cite{khuller1999budgeted}, extended to general monotone functions by Sviridenko~\cite{sviridenko2004note}, with the ratio $\gamma$ in the one step that uses diminishing returns.

\paragraph{Proof of Theorem~\ref{thm:caa}.}
Consider the residual value $f_s(X) = f(X \cup \{s\}) - f(\{s\})$ on $V \setminus \{s\}$ with budget $B - c_s$. It is zero at $\emptyset$, monotone, and has the same ratio $\gamma$ on the pairs the greedy meets. Since $s \in X^\star$, the set $X^\star \setminus \{s\}$ is feasible for the residual problem and $f_s(X^\star \setminus \{s\}) = f(X^\star) - f(\{s\})$. $\mathrm{SG}(s)$ is exactly the greedy on $f_s$, so Lemma~\ref{lem:greedy} and the remark after it give $f_s(\mathrm{SG}(s) \setminus \{s\}) \ge (1 - e^{-\gamma})(f(X^\star) - f(\{s\})) - \delta$; adding $f(\{s\})$ to both sides gives the bound, and the bound is at least $(1 - e^{-\gamma}) f(X^\star)$ exactly when $f(\{s\}) \ge e^{\gamma} \delta$. The second sentence of the theorem is Proposition~\ref{prop:halves}. \qed

\begin{proposition}[both halves are necessary]\label{prop:halves}
Neither $G^0$ nor the best single store has a constant guarantee, even for additive $f$.
\end{proposition}
\begin{proof}
\emph{Unseeded greedy.} $V = \{s, d\}$, $c_s = B$, $f(\{s\}) = 1$, $c_d = 1$, $f(\{d\}) = 1/B + \varepsilon$. The ratio of $d$ exceeds that of $s$, so $G^0$ buys $d$ first; then $s$ no longer fits and $f(G^0) = 1/B + \varepsilon$ against $f(X^\star) = 1$. \emph{Single store.} $V = \{s, d_1, \dots, d_m\}$, $c_s = B/2$, $c_{d_j} = B/(2m)$, $f$ additive with every store worth $1$: the best single store is worth $1$, $X^\star = V$ is worth $m + 1$, and $\mathrm{SG}(s) = V$.
\end{proof}

\begin{corollary}[the greedy consumes only comparisons]\label{cor:proxy}
If a proxy ranks the stores that fit in the same order as their true gains per byte at every round, the seeded greedy run on the proxy returns the same layout as the one run on $f$, and Theorem~\ref{thm:caa} holds for it.
\end{corollary}
\begin{proof}
The greedy's path is determined by the argmax at each round and by the costs, never by the values of the gains.
\end{proof}
The corollary is what lets the probe stand in for $f$ in Step~3: only the order of the deep stores' gains per byte is used. CAA computes this order once, before any store is placed. Store costs differ by up to $8\times$ across layers while the gains differ by less than $2\times$, so the order is set mainly by the costs, which do not change between rounds. We assume, and do not verify here, that this one order agrees with the order at every round, which is the premise of Corollary~\ref{cor:proxy}. For the original trained objective value, one would have to do many full training runs, which is not feasible.

\subsection{The premise on trained networks.}
\label{app: premise}
Theorem~\ref{thm:caa} needs the seed, the finest layer's store of the reach, to belong to a best feasible layout. Table~\ref{tab:premise} compares CAA on three networks with layouts within the same budget that hold no first-layer store, three random seeds each. In the first two, CAA is run with the first layer excluded and the long store placed at the second or at the third layer. The third holds 4-frame stores at layers 2 to 6. CAA has the highest mean on all three networks, which supports that among other best alternatives, having the seed provides the best empirical performance (or seed is in the empirically optimal layout). Due to compute constraints, we cannot consider every possible layout without the seed on every network and dataset. We restrict ourselves to these 3 layouts and 3 networks and the IPN dataset.
\begin{table}[H]
\centering\footnotesize
\setlength{\tabcolsep}{4pt}
\begin{tabular}{@{}lccc@{}}
\toprule
\resultheading{Layout} & \resultheading{Reference} & \resultheading{Net A} & \resultheading{Net B} \\
\midrule
CAA                          & 92.08 $\pm$ 1.34 & 91.37 $\pm$ 0.59 & 92.02 $\pm$ 1.42 \\
Long store at layer 2        & 85.31 $\pm$ 4.21 & 89.15 $\pm$ 1.71 & 89.82 $\pm$ 0.68 \\
Long store at layer 3        & 87.03 $\pm$ 0.02 & 87.78 $\pm$ 1.67 & 86.30 $\pm$ 1.19 \\
4 frames at layers 2 to 6    & 82.82 $\pm$ 4.85 & 82.33 $\pm$ 3.81 & 84.39 $\pm$ 2.02 \\
\bottomrule
\end{tabular}
\caption{Premise on trained networks: CAA against layouts within the same budget that hold no first-layer store (six-class IPN test mAP, mean and sample standard deviation of three seeds). The reference network, Net A and Net B have (16, 32, 32, 64, 64, 128), (8, 16, 32, 64, 128, 128) and (32, 64, 64, 128, 128, 128) channels.
}
\label{tab:premise}
\end{table}

\subsection{The ratio on a trained network.}
\label{app: gamma}
Section~\ref{sec:caa} treats allocation as an approximately submodular knapsack: stores at different layers capture overlapping motion cues and the ratio $\gamma$ measures how much their gains overlap. In that definition $f$ is the accuracy of the trained network, which the probe of Step~1 only estimates, and the theorem uses $\gamma$ only on the pairs $(X, A)$ where $X$ is a set the greedy has built and $A$ is a set of stores it has yet to add (Lemma~\ref{lem:greedy}). Here we evaluate $\gamma$ on the trained $f$ itself, by training every layout of a small menu and reading the gains from the test metric.

We measure $\gamma$ directly on Thymio (only dataset where it is computationally feasible for us--114 training runs), where the menu is the seed $s$ and five 4-frame deep stores. We train all 32 layouts that contain $s$, the five single deep stores and the network with no store, three seeds each, and take $f$ as the mean test AUC. From the seed, the five deep stores gain $12.3$ points separately and $5.5$ together, $\gamma = 2.23$, and every one of the 26 sets $A$ of two or more deep stores has $\gamma \ge 1.56$. From the empty layout, the six stores gain $27.7$ points separately and $10.1$ together, $\gamma = 2.74$, and every one of the 31 sets $A$ that contain $s$ has $\gamma \ge 1.11$. So $f$ is submodular on all 57 pairs. These are the pairs at the two start sets of the greedy, $\emptyset$ and $\{s\}$, where every gain is more than twice the standard error of a difference of two layout means (0.84 points).

\end{document}